\documentclass{article}

\usepackage{microtype}
\usepackage{graphicx}
\usepackage{subcaption}
\usepackage{booktabs} 

\usepackage{xspace}

\usepackage[preprint]{icml2027}

\usepackage{amsmath}
\usepackage{amssymb}
\usepackage{mathtools}
\usepackage{amsthm}
\usepackage{multirow}
\usepackage{makecell}
\usepackage{amssymb}    
\usepackage{amsmath}
\usepackage{tabularx}
\usepackage{xspace}
\usepackage[table]{xcolor}

\usepackage[capitalize,noabbrev]{cleveref}

\newcommand{\alg}{\textsc{AutoIR}\xspace}

\theoremstyle{plain}

\theoremstyle{definition}

\theoremstyle{remark}

\usepackage[textsize=tiny]{todonotes}

\icmltitlerunning{AutoIR: Auto Research for Image Restoration with LLM Agents}

\begin{document}

\twocolumn[
  \icmltitle{AutoIR: Auto Research for Image Restoration with LLM Agents}




  \begin{icmlauthorlist}
    \icmlauthor{Zheyuan Li}{um}
    \icmlauthor{Boyun Li}{um}
    \icmlauthor{Jinjin Gu}{insait}
    \icmlauthor{Kemou Li}{um}
    \icmlauthor{Chao Dong$^\dagger$}{siat}
    \icmlauthor{Jiantao Zhou$^\dagger$}{um}
  \end{icmlauthorlist}

  \icmlaffiliation{um}{University of Macau}
  \icmlaffiliation{siat}{SIAT}
  \icmlaffiliation{insait}{Institute for Computer Science, Artificial Intelligence and Technology, Sofia University ``St. Kliment Ohridski'', Sofia, Bulgaria}

  \icmlcorrespondingauthor{Chao Dong}{chao.dong@siat.ac.cn}
  \icmlcorrespondingauthor{Jiantao Zhou}{jtzhou@um.edu.mo}

  \icmlkeywords{Machine Learning, ICML, Image Restoration, LLM Agents}

  \vskip 0.3in
]
\printAffiliationsAndNotice{} 




\begin{abstract}

Existing image restoration (IR) research follows a human-driven paradigm, where researchers manually characterize degradations, design specialized architectures, and iteratively tune models through empirical evaluation. 
Despite significant progress, this paradigm requires substantial per-scenario human expertise and is difficult to scale manually across diverse degradation scenarios.
In this work, we introduce the first instantiation of the \textit{Auto Research} paradigm to IR, enabling an autonomous closed-loop workflow that characterizes observed degradations, specializes restoration models, and iteratively refines with minimal human intervention. Based on this paradigm, we present \alg, an agentic IR framework consisting of three key components: Degradation Characterization (DC), Restorer Specialization (RS), and Closed-loop Refinement (CR).
Specifically, DC characterizes target degradations, RS develops degradation-specialized restorers, and CR iteratively refines both degradation perception and restoration models through autonomous feedback loops.
%
Unlike existing approaches, such as all-in-one image restoration, neural architecture search, and agentic model composition, which only reduce human effort in specific aspects of IR, \alg automates the research process as a whole in a closed-loop manner.
%

\end{abstract}    
\section{Introduction}

\begin{figure}[t]
\centering
\includegraphics[width=\columnwidth]{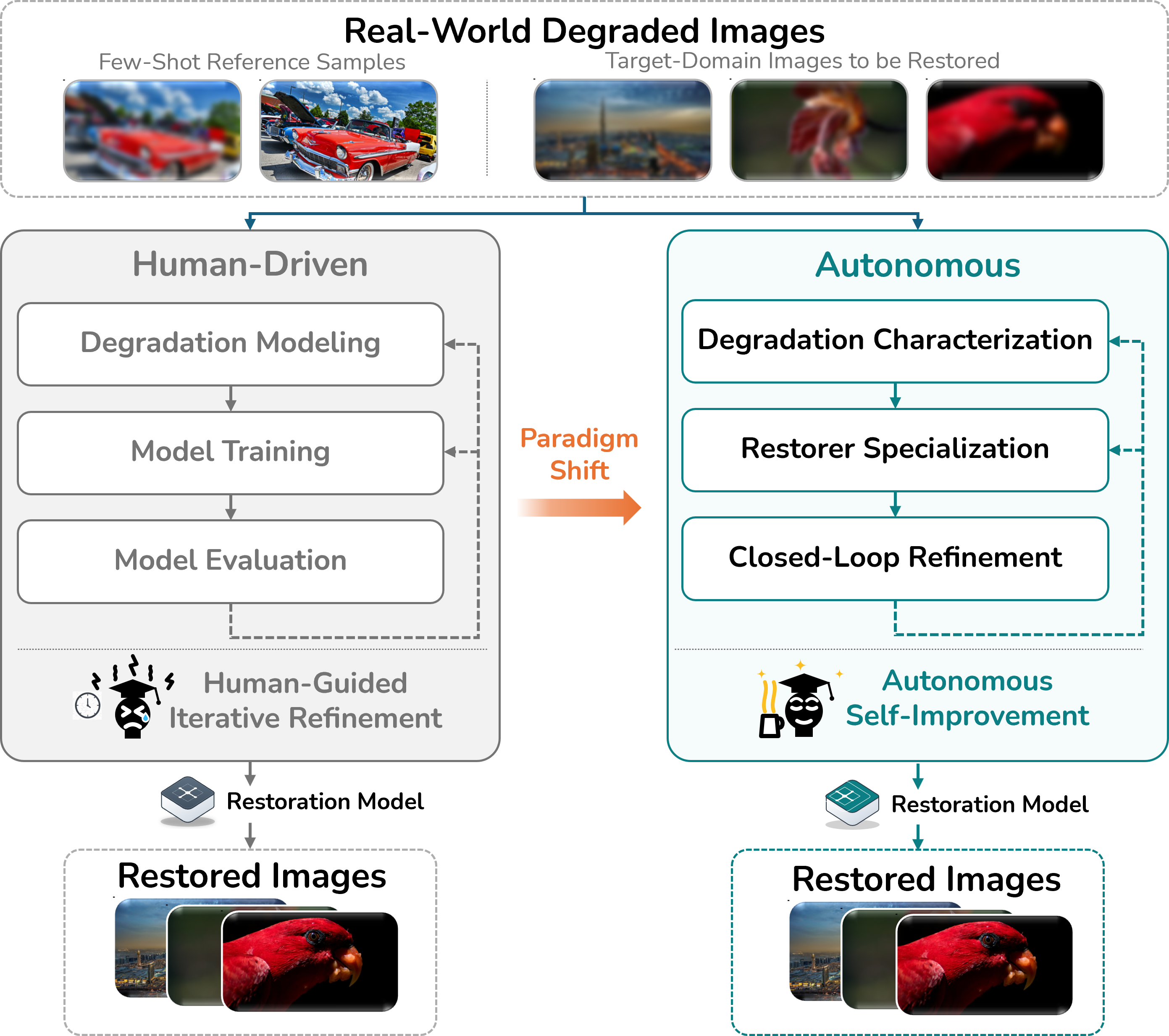}
\caption{Paradigm shift from human-driven to \textit{Auto Research} IR. Traditional development relies on manual degradation modeling, architecture design, and iterative tuning, whereas \alg autonomously closes the loop for automation with three stages: DC, RS and CR.}
\label{fig:paradigm_shift}
\end{figure}

Large language model~(LLM)-driven agents catalyze a shift toward \textit{Auto Research}, in which autonomous systems conduct the research lifecycle from hypothesis formulation and experimentation to evaluation and iterative refinement~\cite{lu2024ai, schmidgall2025agent}. 
Advances in multimodal foundation models and agentic frameworks show that tasks traditionally dependent on human expertise can increasingly be automated~\cite{boiko2023autonomous}.
Together with vision-language model~(VLM)-based image quality assessment~\cite{li2026q, you2024depicting, chen2024iqagpt} and feedback-driven optimization, these capabilities make end-to-end autonomous research workflows increasingly feasible.
However, although the image restoration (IR)~\cite{liang2021swinir, zamir2022restormer, chen2022simple, ledig2017photo, zhang2017beyond, lim2017enhanced, zhang2018image} has achieved remarkable progress across denoising~\cite{zhang2017beyond, zhang2018ffdnet}, deblurring~\cite{nah2017deep}, and JPEG artifact removal~\cite{dong2015compression, zhang2021towards}, the research process remains profoundly human-driven: researchers must manually characterize degradations, design networks, tune model hyperparameters, evaluate results on benchmarks, and iteratively refine for each degradation scenario, as shown in Figure \ref{fig:paradigm_shift}. 
This persistent bottleneck raises a question: \textbf {Can the Auto Research paradigm be extended to IR to automate model development?}

While various empirical attempts have been made to mitigate human effort in IR, they fall short of realizing such an autonomous paradigm, typically addressing only isolated stages of the pipeline. 
First, AiOIR restoration models~\cite{li2022all, potlapalli2023promptir, conde2024instructir, luo2024controlling, Wang_2026_CVPR} fix both the degradation mixture and network architecture before deployment, limiting their ability to specialize to an encountered scenario.
Second, neural architecture search~(NAS) methods~\cite{zhang2022memory, moser2023hitchhiker} automate architecture design for a predefined restoration task, but do not jointly infer and revise the target degradation model.
Third, existing agent-driven vision frameworks~\cite{chen2024restoreagent, chen2024hybrid, zhu2025intelligent} compose fixed pre-trained tools, rather than autonomously developing a target-specific restorer.


To address these challenges, we propose \textbf{\alg}, the first agentic framework that instantiates the Auto Research paradigm for IR, as illustrated on the right of Figure~\ref{fig:paradigm_shift}.
Rather than engineering another empirical network tailored to a fixed task, we position \alg as a general autonomous framework that automates the complete restoration research lifecycle through three interconnected stages: Degradation Characterization (DC) for hypothesis formation, Restorer Specialization (RS) for experimental model development, and Closed-Loop Refinement (CR) for evaluation and hypothesis revision.

An advantage of \alg is its intrinsic generalization to complex degradations, which we validate under a few-shot restoration setting.
Unlike conventional tasks (e.g., standard SR or real-world IR), where large-scale paired data lets supervised training mask the need for autonomous reasoning, the few-shot setting makes direct training impractical and provides a clear test of autonomy.
Under limited observations, the system must mimic human researchers through degradation inference, specialized modeling, and closed-loop refinement.
Importantly, few-shot restoration is adopted merely as a representative validation scenario. It is neither the sole applicable domain nor our ultimate end-task.
As an initial exploration of Auto Research in IR, our goal is to verify the feasibility and effectiveness of this autonomous workflow, paving the way for broader IR scenarios.

Specifically, within this validation instantiation, instead of relying on a large-scale paired dataset, DC analyzes few-shot LQ-HQ pairs to quantitatively estimate degradation types, parameters, and sequences.
Based on the characterized degradation properties, RS customizes the network architecture and trains a lightweight restorer that concentrates model capacity on the target scenario.
CR then evaluates both the perceptual hypotheses of DC and the training dynamics of RS, feeding diagnostic feedback back into the loop to jointly refine degradation characterization and model configuration without human intervention.
Through the closed-loop synergy of these three modules, \alg demonstrates strong restoration capability via the autonomous workflow.

In summary, our main contributions are as follows:
\begin{itemize}
    \item 
    We propose \alg that introduces the Auto Research paradigm to the IR field for the first time. This paradigm shift distinguishes our work from traditional hand-crafted methods, opening a new direction for autonomous IR.
    
    
    \item 
    Testing on few-shot restoration across 24 diverse degradation scenarios, we verify the feasibility, adaptability, and efficiency ($\sim$0.5M parameters) of the autonomous workflow, demonstrating its potential to inspire broader autonomous IR research.
\end{itemize}

\begin{figure*}[t]
\centering
\includegraphics[width=\textwidth]{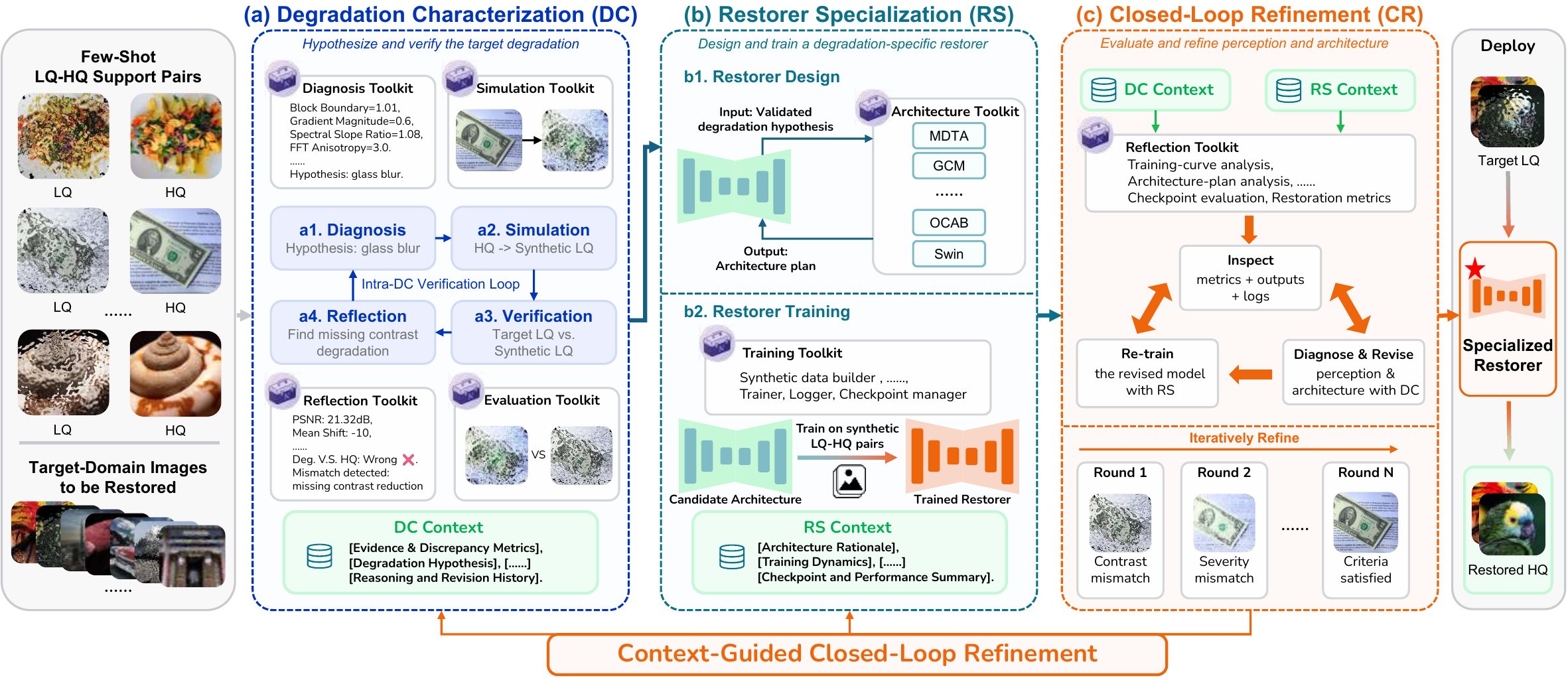}
\caption{Overview of the closed-loop workflow of the proposed \textbf{\alg}. The workflow consists of three interconnected stages: (a) DC analyzes and models degradation properties; (b) RS develops degradation-specialized restoration networks; and (c) CR evaluates intermediate results and feeds contextual feedback to iteratively improve the autonomous workflow.}
\label{fig:pipeline}
\end{figure*}
\section{Related Work}
\subsection{Image Restoration}

Early studies mainly develop task-specific architectures for individual restoration problems, including denoising~\cite{zhang2017beyond, zhang2018ffdnet}, deblurring~\cite{nah2017deep}, and super-resolution~\cite{dong2015image, zhang2018image, li2022blueprint}. 
More recently, the AiOIR paradigm~\cite{li2022all, potlapalli2023promptir, conde2024instructir, luo2024controlling} attempts to unify multiple degradation scenarios within a single static model. 
For example, AirNet~\cite{li2022all} introduces contrastive learning to disentangle degradation-aware representations, while PromptIR~\cite{potlapalli2023promptir} and InstructIR~\cite{conde2024instructir} incorporate degradation prompts or language instructions for adaptive feature modulation. 
Meanwhile, NAS methods~\cite{zhang2022memory, moser2023hitchhiker} have explored automated network design for restoration tasks. However, they assume a predefined degradation setting.
Another line of research explores post-training adaptation, where restoration models are optimized or selected at inference time without requiring large-scale target-domain training. 
Zero-shot and few-shot approaches, such as Double-DIP~\cite{gandelsman2019double} and Neighbor2Neighbor~\cite{huang2021neighbor2neighbor}, exploit internal image statistics or self-supervised consistency to adapt restoration behavior to individual observations. 
More recently, agent-driven restoration frameworks~\cite{chen2024restoreagent, chen2024hybrid, zhu2025intelligent, zuo20254kagent} employ LLMs as high-level planners to analyze degradation inputs and orchestrate existing restoration tools. 

\subsection{Auto Research}
Autonomous research aims to automate the full lifecycle of scientific discovery from hypothesis generation to experimental validation. This paradigm has evolved from domain-specific automated machine learning (AutoML)~\cite{zoph2016neural, real2019regularized} into LLM-driven autonomous agents capable of closed-loop exploration. Early breakthroughs in specialized domains, such as AI-driven protein structure prediction~\cite{jumper2021highly} and algorithmic discovery~\cite{fawzi2022discovering}, demonstrate the potential of automated optimization in natural sciences. 
Recent advancements leverage LLMs and multi-agent workflows to build general-purpose scientific engines. In empirical sciences, systems like Coscientist~\cite{boiko2023autonomous} and ChemCrow~\cite{bran2024chemcrow} autonomously design, execute, and refine physical chemical syntheses by synthesizing knowledge across literature and web tools. In computational domains, frameworks such as AI Scientist~\cite{lu2024ai} and agent-driven evolutionary systems~\cite{romera2024mathematical, schmidgall2025agent} automate machine learning research by iteratively formulating ideas, writing code, executing experiments, and evaluating outcomes. 
\section{Methodology}
\label{sec:methodology}

\subsection{Overall Framework}

\alg mimics human researchers: characterizing target-domain degradations (DC), developing a specialized restoration model (RS), and iteratively refining both hypothesis and design via restoration feedback (CR), as illustrated in Figure~\ref{fig:pipeline}.
This closed-loop development capability distinguishes \alg from existing automated restoration paradigms, as shown in Table~\ref{tab:development_comparison}.
Existing workflows remain confined to partial automation over fixed models: restoration agents (\textit{e.g.}, AgenticIR) omit executable degradation modeling and degradation-correction methods (\textit{e.g.}, IKC) omit LLM reasoning, leaving the full model-development lifecycle unaddressed.
By contrast, \alg unifies all four capabilities under restoration feedback, automating the entire end-to-end workflow.

As an initial exploration of Auto Research in IR, we aim to validate this loop's feasibility and generalization rather than chase single-task gains.
Unlike data-abundant tasks (e.g., SR or real-world IR) where supervised training masks autonomous reasoning, few-shot restoration makes direct training impractical and serves merely as a validation scenario, rather than the only setting or our final goal.
Accordingly, we represent these limited observations as $\mathcal{S}_{\mathrm{supp}}=\{(I_{\mathrm{LQ}}^i,I_{\mathrm{HQ}}^i)\}_{i=1}^{N}$ alongside the target set $\mathcal{X}_{\mathrm{LQ}}$.

\begin{table}[t]
\centering
\caption{Comparison with representative restoration workflows.}
\label{tab:development_comparison}
\footnotesize
\setlength{\tabcolsep}{1pt}
\renewcommand{\arraystretch}{1.15}
\begin{tabular}{@{}lcccc@{}}
\toprule
Method
& LLM
& \makecell{Executable\\degradation\\pipeline}
& \makecell{Restorer\\training}
& \makecell{Restoration\\feedback} \\
\midrule
\makecell[l]{Restoration agents\\
(\textit{e.g.} AgenticIR)}
& $\checkmark$ & $\times$ & $\times$ & $\checkmark$ \\
\makecell[l]{Degradation correction\\
(\textit{e.g.} IKC)}
& $\times$ & $\checkmark$ & $\times$
& $\checkmark$ \\
\textbf{\alg}
& $\checkmark$ & $\checkmark$ & $\checkmark$
& $\checkmark$ \\
\bottomrule
\vspace{-15pt}
\end{tabular}
\end{table}

Specifically, given a degraded image set $\mathcal{X}_{LQ}$ and a few-shot
target-domain support set
$\mathcal{S}_{\mathrm{supp}}$,
DC analyzes $\mathcal{S}_{\mathrm{supp}}$ to characterize the degradation
chain, including degradation types, parameters, and execution
orders. 
Rather than assuming a predefined degradation, DC establishes
a degradation hypothesis from observed evidence and verifies it through
simulation-feedback cycles.

Then, RS functions as an autonomous model developer. Based on the
characterized degradation chain, it selects suitable restoration
components, constructs a degradation-specialized network, and
trains a restorer using automatically synthesized paired
data generated from HQ images.

Sequentially, the CR serves as a reflective researcher that evaluates both the estimated degradation chain and the developed restorer. When performance limitations are detected, the CR provides feedback based on the agentic context to revise the degradation hypothesis and model configuration, thereby triggering a new DC-RS cycle until the restoration performance satisfies the termination criterion.

Finally, \alg outputs the finalized restorer
$F_{\phi}^*$, which is deployed to restore $\mathcal{X}_{LQ}$:
\begin{equation}
    \hat{\mathcal{Y}}_{\mathrm{HQ}}
    =
    F_{\phi}^*(\mathcal{X}_{LQ}),
\end{equation}
where $\hat{\mathcal{Y}}_{\mathrm{HQ}}$ is the restored HQ image set.

\subsection{Degradation Characterization}

\label{sec:DC}
DC formulates the unknown target
degradation as an ordered chain $\mathcal{D}_\theta$ of $K$ parameterized operators: 
\begin{equation}
    \mathcal{D}_\theta = d_K(\cdot, \theta_K) \circ \cdot\cdot\cdot \circ d_1(\cdot, \theta_1),
\end{equation}
where $d_k$ and $\theta_k$ denote the type and parameters of the
$k$-th degradation operator, respectively. As illustrated in
Figure~\ref{fig:pipeline}(a), DC identifies this chain through an
iterative hypothesis--simulation-verification process, denoted $\mathsf{DC}$.

\noindent\textbf{Signal-Driven Diagnosis.}
Given $\mathcal{S}_{\mathrm{supp}}$, DC first invokes the diagnosis toolkit $\mathbb{T}_{\mathrm{sdd}}$ to construct an initial degradation hypothesis. Rather than relying solely on visual judgment, the toolkit extracts complementary evidence for different corruption categories, including block and quantization statistics for compression, frequency and directional characteristics for blur, residual statistics for noise, and intensity-distribution changes for global adjustments. The agent integrates these measurements with multimodal observations and physically plausible degradation-order constraints to characterize  $\mathcal{D}_\theta^{(0)}$ at the intra-DC iteration $(0)$:
\begin{equation}
    \mathcal{D}_\theta^{(0)} = \mathbb{T}_{\mathrm{sdd}}(\mathcal{S}_{\mathrm{supp}}).
\end{equation}

\noindent\textbf{Simulation and Verification.}
Based on the hypothesis, the agent uses the degradation chain $\mathcal{D}_{\theta}^{(0)}$ to generate simulated $\hat{I}_{\mathrm{LQ}}^{(0)}$ with $I_{\mathrm{HQ}}$ and the degradation simulation toolkit $\mathbb{T}_{\mathrm{ds}}$, as shown in Figure \ref{fig:pipeline}(a2).
The $\mathbb{T}_{\mathrm{ds}}$ maps each predicted degradation chain to executable operators and applies them sequentially to the HQ support images. At the intra-DC iteration $(0)$, the simulated LQ $\hat{I}_{\mathrm{LQ}}^{(0)}$ is generated as:
\begin{equation}
    \hat{I}_{\mathrm{LQ}}^{(0)} = \mathbb{T}_{\mathrm{ds}}(I_{\mathrm{HQ}} , \mathcal{D}_{\theta}^{(0)}).
\end{equation}

The agent compares the synthetic $\hat{I}_{\mathrm{LQ}}^{(0)}$ with the observed $I_{\mathrm{LQ}}$ and evaluates their discrepancies using the simulation evaluation toolkit $\mathbb{T}_{\mathrm{se}}$ in Figure \ref{fig:pipeline}(a3).
For deterministic degradations, 
$\mathbb{T}_{\mathrm{se}}$ primarily adopts PSNR to measure the fidelity between the synthetic and observed LQ images.
For stochastic degradations,
such as noise, pixel-wise correspondence becomes unreliable because the exact degradation realization cannot be reproduced. 
In such cases, $\mathbb{T}_{\mathrm{se}}$ switches to degradation-specific characteristic verification, 
including frequency responses for blur, blocking patterns for JPEG, mean shifts for global adjustments, and noise characteristics for stochastic degradations.

\begin{equation}
    e^{(0)} =
\mathbb{T}_{\mathrm{se}}(
\hat I_{\mathrm{LQ}}^{(0)}, I_{\mathrm{LQ}}).
\end{equation}

\noindent\textbf{Perception Reflection.}
Then, as shown in Figure \ref{fig:pipeline}(a4), when $e^{(t)} > \epsilon$ , the reflection toolkit $\mathbb{T}_{\mathrm{pr}}$ converts the verification evidence into targeted revision instructions.
It first adjusts the severity of the current degradation operators within a local neighborhood, since many mismatches arise from inaccurate parameter estimation rather than an incorrect degradation type. If the discrepancy persists, the agent revises the operator type, adds or removes a degradation component, or adjusts the execution order:
\begin{equation}
    \mathcal{D}_{\theta}^{(t+1)} = \mathbb{T}_{\mathrm{pr}}(e^{(t)}, \mathcal{D}_{\theta}^{(t)}).
\end{equation}
For composite degradations, the toolkit progressively isolates deterministic components, such as compression and blur, before reanalyzing the remaining residual for stochastic noise. 
The diagnosis--simulation--verification cycle continues until
$e^{(t)} \leq \epsilon$ or the maximum DC iteration budget is reached.
DC finally outputs the validated degradation characterization
$\mathcal{D}_{\theta}^{*}$, together with a context $c_{\mathrm{DC}}$
containing the supporting evidence and revision history.

\subsection{Restorer Specialization}
\label{sec:RS}
The RS stage converts the validated degradation chain into a specialized restorer. As shown in Figure~\ref{fig:pipeline}(b), RS consists of restorer design and restorer training.

\noindent\textbf{Restorer Design}.
Given $\mathcal{D}_{\theta}^{*}$, the agent queries an architecture
toolkit $\mathbb{T}_{\mathrm{rd}}$ containing restoration components
such as \texttt{SwinBlock}, \texttt{MDTA}, \texttt{OCAB}.
It selects and configures suitable components according to $\mathcal{D}_{\theta}^{*}$ using toolkit $\mathbb{T}_{rd}$, producing an architecture
configuration $\phi$.
Rather than mapping each predicted degradation type to a fixed
architecture, $\mathbb{T}_{\mathrm{rd}}$ jointly considers the
degradation structure, severity, signal confidence, and potential
optimization risk. A compact Swin-based architecture serves as the
conservative default. Specialized components are activated only when
supported by reliable degradation evidence; for example,
spatial-attention modules are preferred for high-confidence structured
motion blur, whereas color-preprocessing or global-modulation modules
are considered for reliably identified contrast-related degradations.
When the characterization remains uncertain or contradictory, the
toolkit retains the default architecture to avoid harmful
over-specialization. The resulting architecture is formulated as:
\begin{equation}
    \phi = \mathbb{T}_{\mathrm{rd}}(\mathcal{D}_{\theta}^{*}, c_{\mathrm{DC}}).
\end{equation}

All candidate designs are constrained to a comparable parameter budget by adjusting their channel dimensions, ensuring that specialization benefits do not arise merely from increased model capacity.

\begin{table*}[t]
\centering
\caption{
Quantitative comparison on DIV2K, LSDIR, and SIDD, together with
model efficiency at $512\times512$ resolution.
The best and second-best results are highlighted in
\textbf{bold} and \underline{underlined}, respectively.
$\dagger$ denotes models trained on SIDD.
}
\label{tab:performance_efficiency_comparison}
\small
\setlength{\tabcolsep}{2.2pt}
\resizebox{\textwidth}{!}{%
\begin{tabular}{cc ccc ccc ccc ccc}
\toprule
\multirow{2}{*}{Category}
& \multirow{2}{*}{Method}
& \multicolumn{3}{c}{DIV2K}
& \multicolumn{3}{c}{LSDIR}
& \multicolumn{3}{c}{SIDD}
& \multicolumn{3}{c}{Model Efficiency} \\
\cmidrule(lr){3-5}
\cmidrule(lr){6-8}
\cmidrule(lr){9-11}
\cmidrule(lr){12-14}
& &
PSNR $\uparrow$ & SSIM $\uparrow$ & LPIPS $\downarrow$ &
PSNR $\uparrow$ & SSIM $\uparrow$ & LPIPS $\downarrow$ &
PSNR $\uparrow$ & SSIM $\uparrow$ & LPIPS $\downarrow$ &
Params. (M) $\downarrow$ & MACs (G) $\downarrow$ &
Latency (ms) $\downarrow$ \\
\midrule

\multirow{2}{*}{Denoise}
& X-Restormer
& \underline{20.98} & \underline{0.6261} & 0.4843
& \underline{19.43} & \underline{0.5680} & 0.4842
& \textbf{31.95} & \underline{0.7163} & \textbf{0.4213}
& 26.04 & 717 & 411.2 \\
& MambaIR-V2
& 19.48 & 0.5501 & 0.5139
& 18.21 & 0.5127 & 0.5029
& 18.33 & 0.4257 & 0.6366
& 22.66 & 1648 & 8123.6 \\
\midrule

\multirow{7}{*}{AiOIR}
& AirNet
& 19.67 & 0.5921 & 0.4890
& 18.79 & 0.5566 & \underline{0.4755}
& 23.66 & 0.3846 & 0.5905
& 8.93 & 1175 & 549.0 \\
& PromptIR
& 20.62 & 0.6109 & 0.4866
& 19.37 & 0.5645 & 0.4797
& 24.33 & 0.4061 & 0.5771
& 35.59 & 691 & 354.1 \\
& DFPIR
& 17.77 & 0.5123 & 0.5344
& 16.10 & 0.4699 & 0.5203
& 26.42 & 0.5308 & 0.5419
& 31.10 & 662 & 359.9 \\
& R2R
& 17.48 & 0.5661 & 0.4932
& 16.88 & 0.5314 & 0.4835
& 22.77 & 0.3769 & 0.5855
& 30.92 & \textbf{76} & 153.8 \\
& DCPT
& 17.66 & 0.5839 & 0.4993
& 16.98 & 0.5334 & 0.4929
& 23.16 & 0.3908 & 0.5823
& 35.59 & 691 & 354.6 \\
& DATPRL-IR (5-task)
& 17.99 & 0.5672 & 0.5031
& 17.48 & 0.5261 & 0.4926
& 16.06 & 0.2242 & 0.6598
& 42.56 & 746 & 421.8 \\

& N2N
& 20.74 & 0.6169 & \underline{0.4829}
& 19.29 & 0.5657 & 0.4764
& 24.86 & 0.4141 & 0.5642
& 1.26 & \underline{78} & \textbf{11.0} \\
\midrule

\multirow{1}{*}{Adaptation}
& DIP
& 20.35 & 0.5894 & 0.5872
& 18.65 & 0.4957 & 0.5959
& 26.15 & \textbf{0.7545} & 0.5754
& \underline{0.57} & -- & -- \\

\midrule

Agent
& AgenticIR$^{\dagger}$
& 20.25 & 0.5672 & 0.5002
& 18.56 & 0.5397 & 0.5047
& \underline{31.81}$^\dagger$ & 0.7900$^\dagger$ & \underline{0.4433}$^\dagger$
& -- & -- & -- \\
\midrule

\rowcolor{black!8}
\makecell{\textbf{Auto}\\\textbf{Research}}
& \makecell{\textbf{\alg{} (Ours)}}
& \textbf{27.63} & \textbf{0.7711} & \textbf{0.3793}
& \textbf{25.18} & \textbf{0.7153} & \textbf{0.3738}
& 30.59 & 0.6743 & 0.4512
& \textbf{0.42} & 111 & \underline{98.3} \\

\bottomrule
\end{tabular}%
}

\end{table*}

\begin{figure*}[t]
\centering
\includegraphics[width=\textwidth]{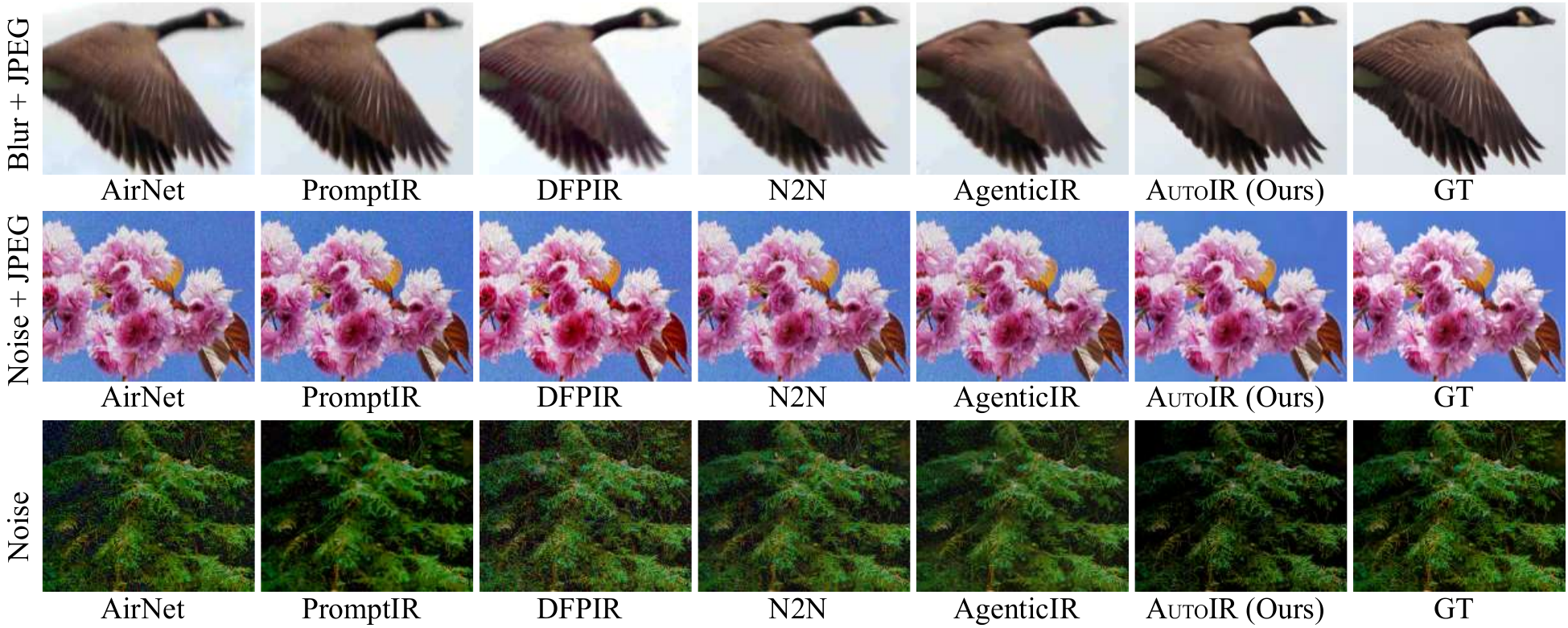}
\caption{Visualization comparison of different IR methods under single and composite degradation scenarios, including Motion Blur + JPEG (first row), Speckle Noise + JPEG (second row), and Impulse Noise (third row).}
\label{fig:visualization}
\end{figure*}

\noindent\textbf{Restorer Training}.
 Given an external HQ image dataset $\mathcal{H}_{\mathrm{HQ}}$, RS applies the $\mathcal{D}_{\theta}^{*}$ to build a synthetic paired training set with the toolkit $\mathbb{T}_{\mathrm{ds}}$ in DC:
\begin{equation}
    \mathcal{T}_{\mathrm{sim}}
    =
    \left\{
    \left(
    \mathbb{T}_{\mathrm{ds}}
    (H^j, \mathcal{D}_{\theta}^{*}),
    H^j
    \right)
    \right\}_{j=1}^{M},
    H^j \in \mathcal{H}_{\mathrm{HQ}}.
\end{equation}
The selected architecture is instantiated as a restorer
$F_{\phi}(\cdot)$ as shown in Figure \ref{fig:pipeline}(b2). It is subsequently trained on
$\mathcal{T}_{\mathrm{sim}}$:
\begin{equation}
    \left\{
    F_{\phi},
    c_{\mathrm{RS}}
    \right\}
    =
    \mathbb{T}_{\mathrm{rs}}
    \left(
    \phi,
    \mathcal{T}_{\mathrm{sim}}
    \right),
\end{equation}
where $\mathbb{T}_{\mathrm{rs}}$ denotes the training toolkit and $c_{\mathrm{RS}}$ records the architecture rationale, optimization trajectory, validation metrics, etc., for subsequent inspection by CR.

\subsection{Closed-Loop Refinement}
\label{sec:CR}

CR evaluates the intermediate outcomes of DC and RS and provides
targeted feedback when the current degradation characterization or
restorer configuration is suboptimal. At the outer $[n]$-th \alg iteration,
the reflection toolkit $\mathbb{T}_{\mathrm{CR}}$ evaluates the
current restorer $F_{\phi}^{[n]}$ on
$\mathcal{S}_{\mathrm{supp}}$ by jointly inspecting restoration
quality, training dynamics, and checkpoint behavior recorded in
$c_{\mathrm{DC}}^{[n]}$ and $c_{\mathrm{RS}}^{[n]}$.
Based on this evidence, CR determines whether the degradation chain, restorer development, or both require revision.
The revision instructions of $\mathcal{D}_{\theta}^{[n]}$ and $\phi^{[n]}$ are denoted as $\Delta\mathcal{D}_{\theta}^{[n]}$ and $\Delta\phi^{[n]}$, respectively. CR can be formulated as:
\begin{equation}
    \left\{
    \Delta\mathcal{D}_{\theta}^{[n]},
    \Delta\phi^{[n]}
    \right\}
    =
    \mathbb{T}_{\mathrm{CR}}
    \left(
    c_{\mathrm{DC}}^{[n]},
    c_{\mathrm{RS}}^{[n]},
    F_{\phi}^{[n]},
    \mathcal{S}_{\mathrm{supp}}
    \right).
\end{equation}

CR selectively returns the feedback to DC or RS to revise the
degradation hypothesis and model configuration:
\begin{equation}
    \left\{
    \mathcal{D}_{\theta}^{[n+1]},
    c_{\mathrm{DC}}^{[n+1]}
    \right\}
    =
    \mathsf{DC}
    \left(
    \mathcal{S}_{\mathrm{supp}};
    \Delta\mathcal{D}_{\theta}^{[n]}
    \right),
\end{equation}
where DC stage is denoted as $\mathsf{DC}(\cdot)$. RS then incorporates the revised degradation hypothesis and the model
feedback to construct and train an updated restorer:
\begin{equation}
    \left\{
    F_{\phi}^{[n+1]},
    c_{\mathrm{RS}}^{[n+1]}
    \right\}
    =
    \mathsf{RS}
    \left(
    \mathcal{D}_{\theta}^{[n+1]},
    \mathcal{H}_{\mathrm{HQ}};
    \Delta\phi^{[n]}
    \right),
\end{equation}
where the RS stage is denoted as $\mathsf{RS}(\cdot)$. The updated restorer is subsequently trained and evaluated again, forming a closed loop among degradation characterization, restorer development, and performance evaluation. 
The process terminates when the stopping criterion is satisfied, no meaningful improvement is observed, or the maximum reflection budget is reached. The finalized restorer $F_{\phi}^{*}$ is then deployed and outputs the restored images $\hat{\mathcal{Y}}_{\mathrm{HQ}}$.

\section{Experiments}
\label{sec:experiments}

\subsection{Implementation Details}

\noindent\textbf{Datasets.} 
We train the restorers on the DIV2K dataset \cite{Agustsson_2017_CVPR_Workshops}. To evaluate model generalization under realistic settings, we benchmark all methods across 24 distinct scenarios comprising 8 single, 8 double, and 8 triple degradations, respectively. 
For each degradation scenario, \alg is provided with $N=5$ paired LQ-HQ support samples.
Each challenge is evaluated on the DIV2K validation set (100 images) and the LSDIR validation set (250 images) \cite{li2023lsdir}, which are widely used in IR.

\noindent\textbf{Restorer Training Details.} 
All task-specific specialists are trained from scratch under bfloat16 mixed precision for 2 epochs, or approximately 15,000 steps, with a batch size of 16 and a patch size of $256\times 256$. This training process employs the AdamW optimizer and an $L_1$ loss, requiring approximately 1.5 GPU-hours on an NVIDIA RTX A6000 GPU for one run. The maximum number of CR rounds is set to 3. The \alg is driven by the DeepSeek-V4 \cite{xu2026deepseek} and Qwen 3.7 \cite{qwen37}.

\noindent\textbf{Degradation Details.} 
To model the physical imaging process, we formulate a structured degradation pool consisting of four corruption categories: 5 noise types $\mathcal{N}$, 4 blur types $\mathcal{B}$, 1 JPEG compression operator $\mathcal{J}$, and 10 global post-processing adjustments $\mathcal{G}$ encompassing brightness, contrast, saturation, and quantization. 
Each operator is parameterized across 5 discrete severity levels uniformly sampled from $[1, 5]$, generating a highly diverse degradation space.
The degradation chain is synthesized by sequentially cascading $S\in[1,3]$ operators sampled from categories.

\noindent\textbf{Metrics.} 
We utilize PSNR and SSIM in RGB space to assess pixel-wise fidelity, alongside LPIPS to evaluate perceptual quality. Hardware efficiency is measured via model size (parameters), computational complexity (Giga-MACs), and inference latency (ms). For the DC accuracy, we report both the classification accuracy of specific degradation types and the severity-level estimation for fine-grained perception.

\noindent\textbf{Experimental Scope.}
This work does not attempt to resolve few-shot IR. Instead, the experiments provide a scope-bounded validation of the \textit{Auto Research} framework.

\begin{table*}[t]
\centering
\caption{
Ablation study of individual components in \alg{} on DIV2K and LSDIR.
Checkpoints are selected on the same five-pair support set per
scenario and evaluated on fixed test inputs.
DC$^{*}$ uses coarse operator vocabularies, while DC$^{\dagger}$ uses rules rather than LLM.
}
\label{tab:ablation_study_wide}
\small
\setlength{\tabcolsep}{3.0pt}
\resizebox{\textwidth}{!}{%
\begin{tabular}{l ccc cc c ccc ccc}
\toprule
\multirow{2}{*}{Configuration}
& \multicolumn{3}{c}{Deg. Perception}
& \multicolumn{2}{c}{Training}
& Reflection
& \multicolumn{3}{c}{DIV2K}
& \multicolumn{3}{c}{LSDIR} \\
\cmidrule(lr){2-4}
\cmidrule(lr){5-6}
\cmidrule(lr){7-7}
\cmidrule(lr){8-10}
\cmidrule(lr){11-13}
& Rand. & Qwen & DC
& Swin & RS & CR
& PSNR $\uparrow$ & SSIM $\uparrow$ & LPIPS $\downarrow$
& PSNR $\uparrow$ & SSIM $\uparrow$ & LPIPS $\downarrow$ \\
\midrule

(a) Random
& \checkmark & & &
\checkmark & & &
16.79 & 0.4850 & 0.5397 &
15.77 & 0.4441 & 0.5330 \\

(b) Qwen 3.7 Plus
& & \checkmark & &
\checkmark & & &
21.46 & 0.6575 & 0.4775 &
19.74 & 0.5948 & 0.4734 \\

(c) w/ DC$^{*}$
& & & \checkmark &
\checkmark & & &
23.81 & 0.6669 & 0.4573 &
21.85 & 0.6116 & 0.4495 \\

(d) w/ DC$^{\dagger}$
& & & \checkmark &
\checkmark & & &
24.27 & 0.7124 & 0.4237 &
22.13 & 0.6491 & 0.4231 \\

(e) w/ DC
& & & \checkmark &
\checkmark & & &
27.16 & 0.7578 & 0.3879 &
24.67 & 0.7015 & 0.3827 \\

(f) w/ DC + RS
& & & \checkmark &
& \checkmark & &
27.20 & 0.7640 & 0.3846 &
24.80 & 0.7073 & 0.3798 \\

\rowcolor{black!8}
(g) \alg{} (Full)
& & & \checkmark &
& \checkmark & \checkmark &
\textbf{27.63} & \textbf{0.7711} & \textbf{0.3793} &
\textbf{25.18} & \textbf{0.7153} & \textbf{0.3738} \\

\bottomrule
\end{tabular}%
}
\end{table*}

\begin{table}[t]
\centering
\caption{
Effect of the maximum round budget in the closed-loop refinement module on DIV2K.
}
\label{tab:reflection_rounds_ablation}
\small
\setlength{\tabcolsep}{3.0pt}
\begin{tabular}{l ccc c}
\toprule
\multirow{2}{*}{Configuration}
& \multicolumn{3}{c}{DIV2K Metrics}
& \multirow{2}{*}{\makecell{Reflections\\Triggered / Total}} \\
\cmidrule(lr){2-4}
& PSNR $\uparrow$
& SSIM $\uparrow$
& LPIPS $\downarrow$
& \\
\midrule

\multicolumn{5}{l}{\textit{Latest Model within Budget}} \\

1-Round
& 27.20
& 0.7640 
& 0.3846
& -- \\

Max-2-Round
& \textbf{27.63}
& \textbf{0.7711}
& \textbf{0.3793}
& 23/24 \\

Max-3-Round
& \underline{27.59}
& \underline{0.7709}
& \underline{0.3807}
& 2/24 \\

\midrule
\multicolumn{5}{l}{\textit{Selected Best within Budget}} \\
\rowcolor{black!8}
3-Round-Best
& \textbf{27.63}
& \textbf{0.7711}
& \textbf{0.3793}
& -- \\

\bottomrule
\end{tabular}

\end{table}

\subsection{Comparisons with Existing Methods}
\noindent\textbf{Quantitative Performance Comparison.}
Table~\ref{tab:performance_efficiency_comparison} compares
\alg with task-specific, all-in-one, adaptation-based,
and agent-based restoration methods.
On the synthetic benchmarks, \alg achieves the best PSNR,
SSIM, and LPIPS on both datasets, reaching
27.63~dB on DIV2K and 25.18~dB on LSDIR.
It surpasses the strongest PSNR baseline, X-Restormer,
by 6.65 and 5.75~dB, respectively, and substantially
outperforms the pretrained-model orchestration baseline
AgenticIR.
On real SIDD images, \alg achieves 30.59~dB,
exceeding DFPIR by 4.17~dB, although X-Restormer and AgenticIR
retain better performance across all three metrics.
These results support the effectiveness of automated
scenario-specific model development across in-distribution
degradations and out-of-distribution noise, while leaving room to
improve the developed restorer on SIDD.

\noindent\textbf{Quantitative Efficiency Comparison.}
The deployed \alg restorer has the smallest reported
parameter count at 0.42M, compared with 0.57M for DIP
and 1.26M for N2N.
At $512\times512$ resolution, it requires 111G MACs,
substantially fewer than most evaluated baselines,
and achieves the second-lowest reported inference
latency of 98.3~ms.
Although N2N is faster and R2R requires fewer MACs,
both provide substantially lower restoration quality.
Overall, \alg combines strong restoration performance
with a compact and efficient deployed model.
These efficiency measurements describe inference
and exclude the preceding automated development cost.

\noindent\textbf{Qualitative Comparison.}
As qualitatively evaluated in Figure~\ref{fig:visualization}, \alg consistently delivers superior visual reconstruction fidelity across both single and composite degradations compared to existing monolithic models and agentic baselines. While PromptIR suffers from severe over-smoothing and loss of high-frequency textures (e.g., the blurred foliage in the third row), \alg preserves sharp, delicate structural contours. Concurrently, modular tool-orchestration systems, like AgenticIR, are constrained by tool-lock and sequential execution, leaving prominent noise and JPEG blocking artifacts on smooth background regions.

\begin{table}[t]
\centering
\caption{
Restoration performance of \alg{} under varying degradation complexities.
Each group contains eight scenarios.
}
\label{tab:degradation_complexity}
\small
\setlength{\tabcolsep}{8.0pt}
\begin{tabular}{ll ccc}
\toprule
Dataset & Metric & 1-Deg. & 2-Deg. & 3-Deg. \\
\midrule
\multirow{3}{*}{DIV2K}
& PSNR $\uparrow$
& 34.67 & 26.80 & 21.43 \\
& SSIM $\uparrow$
& 0.9160 & 0.7761 & 0.6213 \\
& LPIPS $\downarrow$
& 0.1970 & 0.3734 & 0.5674 \\
\midrule
\multirow{3}{*}{LSDIR}
& PSNR $\uparrow$
& 31.94 & 24.19 & 19.40 \\
& SSIM $\uparrow$
& 0.8988 & 0.7194 & 0.5277 \\
& LPIPS $\downarrow$
& 0.1754 & 0.3648 & 0.5812 \\
\bottomrule
\end{tabular}
\end{table}

\begin{table}[t]
\centering
\caption{Degradation chain identification on 24 scenarios.}
\label{tab:degradation_accuracy}
\small
\setlength{\tabcolsep}{10pt}
\begin{tabular}{lrr}
\toprule
Configuration & NED (\%) $\downarrow$ & Exact match $\uparrow$ \\
\midrule
Random         & 93.75 & 1/24 \\
Qwen 3.7 Plus  & 90.28 & 0/24 \\
DC$^{*}$       & 79.17 & 2/24 \\
DC (1 Round)        & 31.25 & 12/24 \\
\rowcolor{black!8}
\textbf{\alg{} (Full)} & \textbf{24.31} & \textbf{13/24} \\
\bottomrule
\vspace{-20pt}
\end{tabular}
\end{table}

\subsection{\alg Analysis}

\noindent\textbf{Ablation Study of Core Components.}
Table~\ref{tab:ablation_study_wide} ablates \alg{}'s core components, where ungrounded baselines~(a, b) fail markedly.
Crucially, active LLM reasoning—rather than hand-crafted prior engineering—drives perception accuracy: replacing the deterministic rule-based controller~(d)~DC$^{\dagger}$ over the exact same signal toolkit with the LLM agent~(e)~DC gains over 2.5~dB across both benchmarks, showing that reconciling conflicting signals and composite interactions requires iterative hypothesis revision beyond static rules.
Fine-grained operator calibration is equally vital, with (e)~DC surpassing its coarse counterpart~(c)~DC$^{*}$ by over 2.8~dB.
For specialization, (f)~RS acts as a confidence-gated safeguard: by retaining the default Swin backbone under uncertain evidence to avoid negative transfer, its scenario-averaged PSNR gain is modest by design, yet it consistently improves SSIM and LPIPS while unlocking substantial gains on targeted cases.
Finally, (g)~CR closes the loop, adding around 0.4~dB by correcting residual perception errors via training feedback.

\noindent\textbf{Analysis of CR Rounds.}
Table~\ref{tab:reflection_rounds_ablation} investigates the impact of the reflection budget in CR. The first CR round improves DIV2K PSNR from 27.20 to 27.63~dB.
Only 2 of 24 scenarios trigger a second CR, and taking the latest checkpoint reduces mean PSNR to 27.59~dB.
We therefore use \textit{3-Round-Best}, allowing a third round when triggered and retaining the checkpoint with the highest support-set PSNR.

\noindent\textbf{Analysis of Degradation Complexity.}
As evaluated in Table~\ref{tab:degradation_complexity}, restoration performance consistently decreases as the degradation chain becomes more complex. From single to triple degradations, \alg suffers a PSNR drop of 13.23~dB on DIV2K and 12.54~dB on LSDIR, accompanied by noticeable increases in LPIPS. The largest degradation occurs when introducing the second corruption, indicating that the interaction between multiple degradation types introduces significant restoration ambiguity. 
The results show \alg's effectiveness under complex degradation and the difficulty of cascaded restoration.


\begin{table}[t]
\centering
\caption{Representative cases. Values show test
PSNR before $\rightarrow$ after each revision.
}
\label{tab:representative_cases}
\small
\setlength{\tabcolsep}{4pt}
\begin{tabular}{lcc}
\toprule
Component & DIV2K & LSDIR \\
\midrule
DC: coarse $\rightarrow$ fine
& $26.10 \rightarrow \mathbf{44.19}$
& $24.88 \rightarrow \mathbf{40.84}$ \\
RS: enable GCM
& $17.25 \rightarrow \mathbf{19.07}$
& $17.27 \rightarrow \mathbf{18.69}$ \\
CR: revise hypothesis
& $20.29 \rightarrow \mathbf{30.43}$
& $19.00 \rightarrow \mathbf{28.26}$ \\
\bottomrule
\end{tabular}
\end{table}

\begin{figure}[t]
    \centering
    \includegraphics[width=\columnwidth]{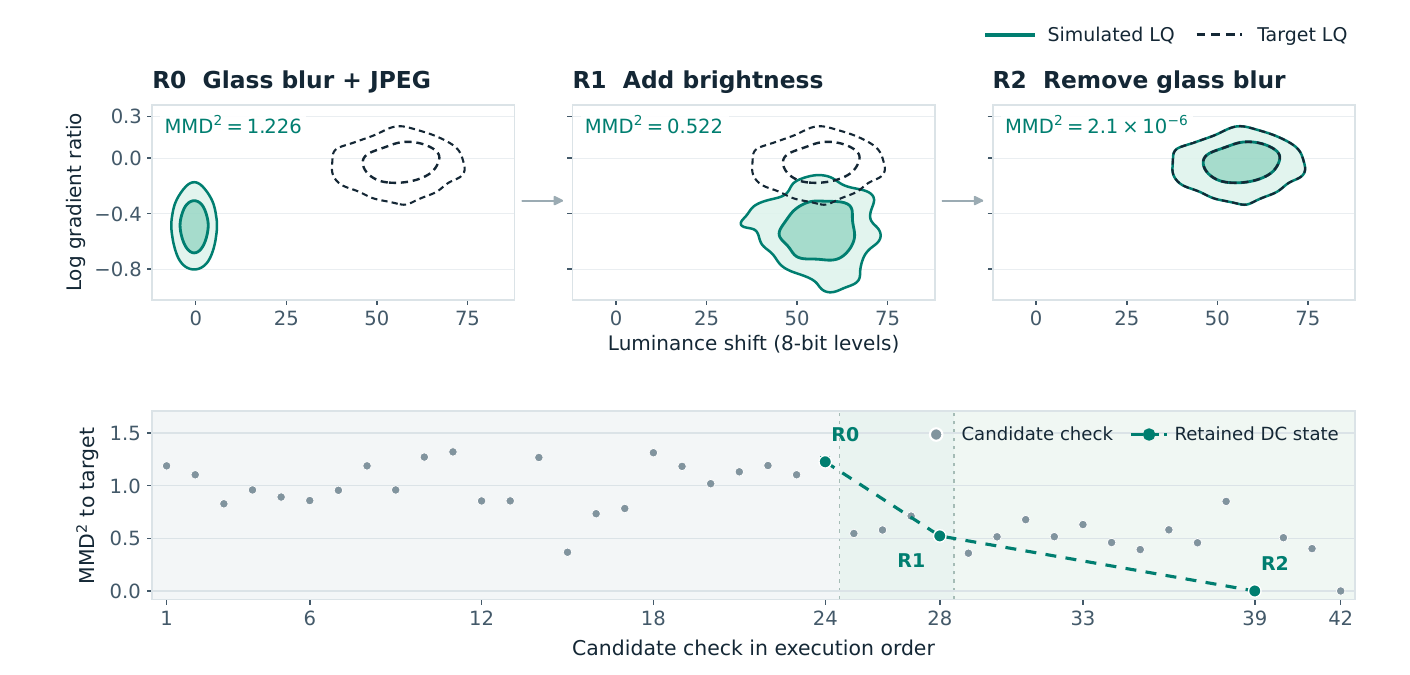}
    \caption{Degradation distribution matching during DC refinement.}
    \vspace{-5pt}
    \label{fig:dc_refinement}
\end{figure}

\begin{table}[t]
\centering
\caption{AutoIR robustness. Means are computed from scenario-averaged
scores across three runs, with $\pm$ sample SD in subscripts.}
\label{tab:autoir_support_robustness}
\small
\setlength{\tabcolsep}{3pt}
\begin{tabular}{@{}lrrr@{}}
\toprule
\multirow{2}{*}{Support} & \multirow{2}{*}{NED (\%) $\downarrow$}
& \multicolumn{2}{c}{PSNR (dB) $\uparrow$} \\
\cmidrule(lr){3-4}
& & DIV2K & LSDIR \\
\midrule
Same support set       & $20.83_{\pm 2.50}$ & $27.694_{\pm 0.383}$ & $25.242_{\pm 0.313}$ \\
Different support sets & $24.40_{\pm 2.93}$ & $27.716_{\pm 0.513}$ & $25.218_{\pm 0.514}$ \\
\bottomrule
\end{tabular}
\end{table}

\begin{table}[t]
\centering
\caption{
AutoIR identifies real noise on SIDD and flags moir\'e
and rain as out-of-library using five paired supports.
}
\label{tab:ood_identification}
\small
\setlength{\tabcolsep}{10.0pt}
\begin{tabular}{lll}
\toprule
Dataset & Degradation & AutoIR identification \\
\midrule
SIDD     & Real noise   & Noise identified \\
UHDM     & Moir\'e      & Out-of-library detected \\
Rain100H & Rain streaks & Out-of-library detected \\
\bottomrule
\end{tabular}
\end{table}


\paragraph{Quantitative Analysis of DC Identification.}
We treat degradation chain identification as an ordered sequence
recovery task, with one token per operator-severity pair.
Normalized edit distance (NED) counts the minimum number of insertions,
deletions, and substitutions needed to match the ground-truth chain,
divides by the longer chain length, and averages over scenarios.
Exact match counts predictions that recover every pair in the correct
order. In Table~\ref{tab:degradation_accuracy}, full \alg{} reduces NED
from 31.25\% to 24.31\% relative to the initial DC predictions and
increases exact matches from 12 to 13 out of 24 scenarios. CR
thus improves chain recovery and yields one additional exact reconstruction.

\noindent\textbf{DC Refinement.}
Figure~\ref{fig:dc_refinement} traces 42 candidate evaluations from
DC's inner loop in one degradation scenario. On 336 held-out images,
adding a brightness adjustment and revising JPEG severity reduces
the squared maximum mean discrepancy (MMD$^2$) between the simulated
and ground-truth degradation feature distributions from 1.226 to
0.522. Removing the spurious glass blur further reduces it to
$2.1 \times 10^{-6}$. The retained states show how DC progressively
improves the distribution match by refining both the degradation
operators and their parameters.

\noindent\textbf{Case Study.}
Table~\ref{tab:representative_cases} shows how DC, RS, and CR address different sources of error. DC replaces an incorrect Gaussian noise hypothesis with impulse noise, raising DIV2K PSNR from 26.10 to 44.19~dB with the same restorer.
Among the 3 out of 24 scenarios, adding GCM gains 1.82~dB, illustrating that the benefit of RS varies in cases.
CR uses training feedback to remove spurious quantization and correct the Poisson noise severity, raising PSNR from 20.29 to 30.43~dB with a fixed architecture.

\noindent\textbf{Robustness.}\label{sec:robustness_study}
Table~\ref{tab:autoir_support_robustness} confirms that AutoIR is robust to both execution stochasticity and support-set variation. Across three repeated runs on the same support set, restoration quality remains highly stable, with PSNR standard deviations below 0.4~dB on both benchmarks. Replacing the support set yields virtually identical performance despite a modest increase in NED, indicating that AutoIR generalizes well without overfitting to specific support examples. At the per-scenario level, the median within-scenario DIV2K PSNR range stays below 0.5~dB.

\noindent\textbf{OOD Study.}\label{sec:ood_study}
AutoIR distinguishes supported degradation hypotheses from
cases beyond its operator library as shown in Table~\ref{tab:ood_identification}. On SIDD, it identifies a
noise-only hypothesis from five paired observations, enabling
specialist training without adding new operators. On UHDM and
Rain100H, it flags moir\'e and rain as out-of-library rather than
forcing a known degradation hypothesis. These cases illustrate
its ability to recognize the current toolkit's limitations,
although they do not establish general-purpose OOD detection.
\section{Conclusion \& Limitation}



In summary, we propose \alg, an agentic framework that instantiates the Auto Research paradigm for IR via an autonomous loop of degradation analysis, model specialization, and refinement.
Using few-shot restoration as a diagnostic testbed, we validate the feasibility and generalization potential of this workflow.
As an initial exploration, our contribution centers on establishing this closed-loop paradigm rather than optimizing a single fixed task, aiming to inspire broader autonomous IR research.

Two primary limitations highlight directions for future work.
First, degradation characterization currently relies on paired LQ-HQ support samples; extending the workflow to unpaired or fully blind real-world settings remains an open challenge.
Second, operating within a predefined, discrete degradation library limits coverage of continuous parameters and unseen degradations.
Enabling future agents to discover new degradation primitives and dynamically expand their hypothesis space will be essential for scaling to open-world restoration.

\section*{AI Use Statement}

We used DeepSeek-V4, ChatGPT and Qwen 3.7 in AutoIR's agentic research workflow for degradation characterization, restorer specialization, and iterative refinement. We used ChatGPT to support the research writing and presentation. 
The authors take full responsibility for the paper's content and conclusions.

\section*{Impact Statement}

AutoIR can reduce the manual effort required to develop specialized image restorers from a small set of paired examples.
This paper presents work whose goal is to advance the field of Image Restoration.
There are many potential societal consequences of our work, none of which we feel must be specifically highlighted here.

\nocite{langley00}

\bibliography{main}
\bibliographystyle{icml2027}

\newpage
\appendix
\onecolumn



\end{document}